\documentclass[11pt]{article}
\PassOptionsToPackage{table}{xcolor}
\usepackage[preprint]{acl}
\usepackage{times,latexsym}
\usepackage[T1]{fontenc}
\usepackage[utf8]{inputenc}
\usepackage{microtype}
\usepackage{amsmath,amsfonts,booktabs,array,tabularx,graphicx}
\usepackage{tikz}
\usetikzlibrary{arrows.meta,positioning}
\usepackage{xurl,flushend}
\definecolor{ink}{HTML}{183348}
\definecolor{sea}{HTML}{006862}
\definecolor{muted}{HTML}{425D6B}
\definecolor{light}{HTML}{E4F2EF}
\newcolumntype{L}[1]{>{\raggedright\arraybackslash}p{#1}}
\newcolumntype{Y}{>{\raggedright\arraybackslash}X}
\newcommand{\prop}[2]{\par\smallskip\noindent\textbf{P#1.}\enspace\emph{#2}\par\smallskip}
\newcommand{\tnote}[1]{\par\smallskip\begin{minipage}{\linewidth}\footnotesize\raggedright \emph{Note.} #1\end{minipage}\par}
\newcommand{\head}[1]{\textbf{#1}}
\newcommand{\expt}{\cellcolor{light}\textcolor{sea}{\textbf{E}}}
\newcommand{\obs}{\cellcolor{ink!7}\textcolor{ink}{\textbf{O}}}
\newcommand{\bench}{\cellcolor{orange!12}\textbf{B}}
\newcommand{\gap}{\textcolor{black!55}{--}}
\title{Marketing to Shopping Agents:\\When More Recommendations Lead to Fewer Authorised Orders}
\author{\mdseries%
  \begin{tabular}[t]{@{}c@{}}
    \textbf{Mohammad Amin Abbasi}\\
    Department of Computer Engineering\\
    Iran University of Science and Technology\\
    Tehran, Iran\\
    \href{mailto:m_abbasi1378@comp.iust.ac.ir}{\small\ttfamily m\_abbasi1378@comp.iust.ac.ir}
  \end{tabular}%
  \hspace{0.9cm}%
  \begin{tabular}[t]{@{}c@{}}
    \textbf{Farnaz Sadat Mirnezami}\\
    Computer Science, Faculty of Science\\
    Ontario Tech University\\
    Ontario, Canada\\
    \href{mailto:farnazsadat.mirnezami@ontariotechu.net}{\small\ttfamily farnazsadat.mirnezami@ontariotechu.net}
  \end{tabular}}
\hypersetup{pdftitle={Marketing to Shopping Agents: When More Recommendations Lead to Fewer Authorised Orders},pdfauthor={Mohammad Amin Abbasi; Farnaz Sadat Mirnezami},pdfkeywords={Agentic commerce, shopping agents, consideration sets, delegation, information disclosure, purchase authorisation}}
\begin{document}
\maketitle
\begin{abstract}
Promoting one product to a shopping agent can cost a retailer sales across its range. An agent uses commercial information to compare offers and to establish whether a shopper's instructions permit a purchase. A cue that changes the preferred offer can displace an alternative whose terms were easier to verify. Conversely, evidence that resolves the last outstanding condition can enable a purchase without changing a single ranking. We integrate research on consideration, delegation and disclosure with studies of shopping agents, mapping seven commercial inputs to five decisions. Experiments document changes in selection. Few trace those changes through to authorised payment. We derive a condition for the reversal and show how a factorial experiment can estimate the value of verification for the shopping episodes in which a cue changes the winner. Six propositions explain how this value depends on the shopper's rule, the evidence already available, the agent's search behaviour and the possibility of asking for approval.
\end{abstract}
\noindent{\small\textbf{Keywords.}\enspace Agentic commerce, shopping agents, consideration sets, delegation, information disclosure, purchase authorisation.}\par

\section{Introduction}

A retailer sells two compatible laptop chargers for less than \$50. Both come with free returns. The retailer documents that promise for one charger on its product page. For the other, the terms sit in a policy document that omits the model number. A shopper asks an assistant to choose a charger, verify free returns before paying and ask for approval if it cannot verify them. The first charger wins. The assistant checks the terms and pays.

Now give the second charger a genuine best-seller badge. Suppose the badge tips the comparison. The assistant still cannot establish that the returns policy covers this model. It asks the shopper for approval, and the shopper misses the message. The promoted charger wins a recommendation and the retailer loses a sale. Adding the missing model number could change the second outcome while leaving the first untouched.

This example poses a question for research on machine marketing \citep{sarstedt2026machine}. \emph{When does promoting an offer increase its share of recommendations but reduce the retailer's authorised orders?} The question also matters to platforms earning revenue from both placement and transactions.

Research on surrogate consumers and online decision aids established how an intermediary can shape the alternatives people consider \citep{solomon1986surrogate,haubl2000aids}. Recent work locates this influence in relationships among firms, customers and agents \citep{gal2017algorithmic,pattabhiramaiah2026agentic}. A shopper can delegate search, selection and spending separately \citep{dias2026journey,suresh2026frontier}. Simulated shopping tasks already distinguish the fit of a product from how far an agent should proceed with it \citep{shimizu2026preference}. Merchant audits also assess whether a website supplies enough evidence to evaluate a buyer's conditions \citep{devalois2026merchant}.

We build on these distinctions by studying a change in \emph{which offer must pass the buyer's test}. A comparison between two offers determines which evidence the agent needs at checkout. If promotion changes the winner, the commercial value of the change depends on what would have happened with the displaced offer. This links decisions that a study of a fixed product, a ranking benchmark or a merchant audit examines separately.

Three implications follow. First, the value of supplying a fact depends on the other facts the agent can already establish. A new disclosure can be decisive, redundant or premature. Second, the prospects of the shoppers whose choices change determine the return to promotion. Average conversion among everyone who selects the product can give the wrong answer. Third, allowing another search or a timely request for approval can protect sales. We develop testable predictions for each implication and specify where they cease to apply.

\section{How a shopper's instructions change the value of information}

\subsection{One fact can serve two decisions}

Consideration-set theory explains why the expected gain from another comparison must justify the cost of making it \citep{hauser1990cost}. Screening models allow consumers to exclude an alternative that fails a required attribute before comparing the survivors \citep{gilbride2004screening}. If the shopper instructs an agent to discard every offer with uncertain returns at the outset, that account is sufficient for the charger example. The badge cannot promote the second charger past the screen.

Delegation allows a different sequence. A buyer might welcome advice on an attractive offer with an uncertain return policy while reserving the right to decide about the risk. That offer remains a candidate for recommendation. It cannot yet be purchased autonomously. The distinction between formal authority and effective control in organisations helps explain how this arrangement can persist \citep{aghion1997formal}. The shopper retains a decision right, yet the intermediary controls the information on which the shopper may exercise it. In information systems, assigning a task and assigning authority over its execution are separate design choices \citep{baird2021delegation}.

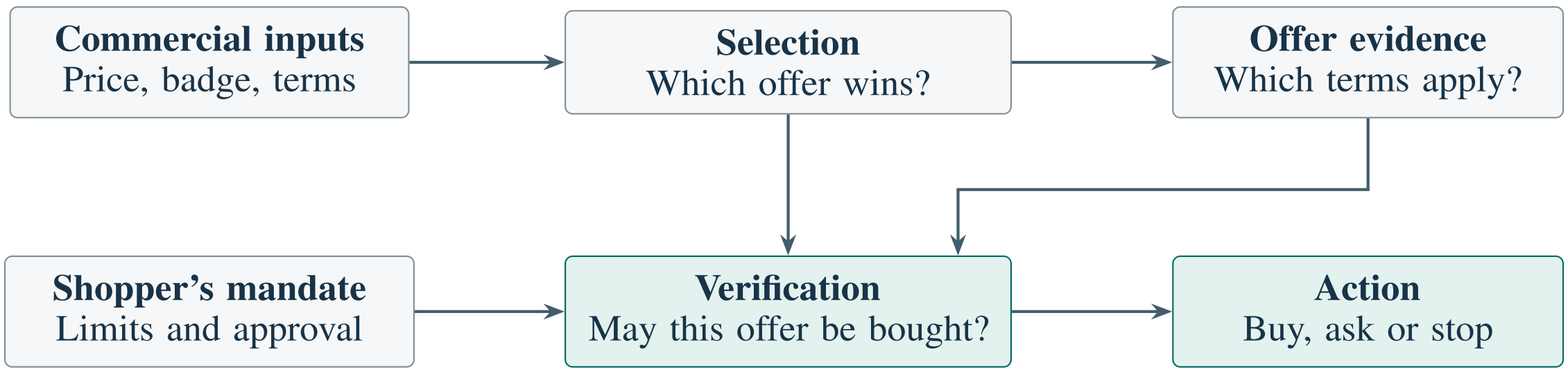
\begin{figure*}[!t]
\centering
\begin{tikzpicture}[x=1cm,y=1cm,font=\fontsize{10pt}{11pt}\selectfont\rmfamily,
box/.style={draw=ink!55,fill=ink!4,rounded corners=2pt,inner sep=5pt,align=center,text=ink},
edge/.style={-{Stealth[length=2mm]},thick,draw=muted}]
\node[box,text width=3.45cm] (input) at (2.0,2.38) {\textbf{Commercial inputs}\\Price, badge, terms};
\node[box,text width=3.9cm] (sel) at (7.52,2.38) {\textbf{Selection}\\Which offer wins?};
\node[box,text width=3.55cm] (mand) at (2.0,0) {\textbf{Shopper's mandate}\\Limits and approval};
\node[box,text width=3.9cm,fill=light,draw=sea] (ver) at (7.52,0) {\textbf{Verification}\\May this offer be bought?};
\node[box,text width=3.37cm] (evi) at (13.05,2.38) {\textbf{Offer evidence}\\Which terms apply?};
\node[box,text width=3.37cm,fill=light,draw=sea] (result) at (13.05,0) {\textbf{Action}\\Buy, ask or stop};
\draw[edge] (input)--(sel);
\draw[edge] (sel)--(evi);
\draw[edge] (mand)--(ver);
\draw[edge] (sel)--(ver);
\draw[edge] (evi.south) -- ++(0,-.68) -| ([xshift=1.62cm]ver.north);
\draw[edge] (ver)--(result);
\end{tikzpicture}
\caption{A shopper who permits recommendation before verification. A change in the winner changes the terms that must be checked. The diagram shows one pass through the decision. An agent allowed to try another offer can return to selection.}\label{fig:decision}
\end{figure*}

The same fact can therefore affect two decisions. Free returns may make a charger more attractive relative to a rival. Evidence of free returns may also establish that the preferred charger qualifies for automatic purchase. A lower price could offset an inconvenient return process in the first comparison. It cannot satisfy a buyer's explicit requirement to verify free returns in the second. Figure~\ref{fig:decision} shows where this difference enters a shopping episode.

The unit of analysis is a shopping episode with one purchase opportunity. An \emph{offer} specifies the product variant, merchant, delivered price and applicable terms. Its identity matters even when two merchants sell the same product. In its launch description of Instant Checkout, for instance, OpenAI listed availability, price and checkout support among the factors used to rank merchants for a given product \citep{openai2025instant}. Product rank could therefore stay constant as the winning merchant changes.

A \emph{mandate} records what the shopper allows the agent to do, under what conditions and with what evidence. We distinguish an authorised automatic order, completed under standing permission, from an order completed after the buyer explicitly approves the particular transaction. Both count towards total authorised orders. A request, a basket addition and a blocked payment attempt count towards neither. We assess authority against the instruction in force when the agent acts.

\subsection{When verification changes behaviour}

Disclosure research asks how information about quality affects buyers and sellers \citep{dranove2010quality}. In delegated shopping a disclosure also has value through its relation to a specific instruction. Consider a shopper who would prefer free returns and a shopper who requires the agent to verify them before paying. Give both the same winning charger. A statement that unambiguously covers the model may reassure either shopper. Only the second shopper has made that check a condition of the agent's authority.

The relevant manipulation is the quality of the evidence for an unchanged offer. Waiving a fee would alter the value of the product. A meta-analysis of return policies shows why this matters, as the dimensions of leniency that encourage purchasing differ from those that influence returns \citep{janakiraman2016returns}. Linking a valid waiver to the exact variant instead lets us study the effect of making a fact easier to establish.

\prop{1}{For a fixed winning offer, making an existing term easier to verify will increase the agent's propensity to attempt automatic purchase more when the shopper requires that verification than when the shopper expresses the same term as a preference.}

The outcome here is the agent's proposed action before any payment safeguard intervenes. It can be measured even when an attempted action would be blocked. An agent might ignore the instruction, ask on every occasion or treat clearer terms as a general signal of trust. Each behaviour could weaken the predicted difference. A useful control provides an equally precise statement about a term unrelated to the mandate.

\subsection{Why the last unresolved condition matters}

Suppose the shopper requires both a delivered price below \$50 and free returns. Let $e_k=1$ when the available evidence establishes that condition $k$ is met, and zero otherwise. For an instruction requiring verification of every condition in the set $M$, eligibility under standing permission is
\begin{equation}
H=\prod_{k\in M}e_k .
\label{eq:rule}
\end{equation}
This rule applies only to offers for which the shopper has granted conditional authority. A standing requirement to ask before payment overrides it. The audit should retain the difference between a known violation and an unresolved fact even though both prevent automatic purchase.

Establishing that condition $j$ is met changes eligibility by $\prod_{k\ne j}e_k$ when $j$ was unresolved. If the total remains unknown, a better returns statement alone cannot complete the check. Once the total is known, the same statement can become decisive. By contrast, two independently sufficient documents covering the \emph{same} condition can substitute for each other. Under that rule the agent needs only one document. The distinction yields a prediction about behaviour beyond the eligibility calculation.

\prop{2}{Two disclosures will have a positive interaction on automatic purchase attempts when each resolves a different required condition, and a negative interaction when either alone resolves the same outstanding condition.}

This prediction assumes truthful, accepted evidence, no other unresolved requirement and room for both disclosures to change behaviour. Vary the two documents independently. Replace absent disclosures with neutral text of the same length and prominence. A general preference for extensive documentation offers little reason for the interaction to change sign when only the logical relation between the facts changes.

\section{Review design and evidence}

\subsection{Selection and scope}

This integrative review organises studies by the decision they help explain \citep{torraco2005writing,snyder2019literature,webster2002analyzing}. We included studies of commercial influences on agent behaviour, models of delegated choice and analyses of market outcomes under intermediation. We used consumer studies to examine the allocation of decision rights and technical work to identify observable actions. Research confined to the automation of a firm's internal marketing tasks fell outside the review.

The initial AI-assisted search used 20 arXiv queries, 15 topical Crossref queries and 36 queries covering 12 journals in marketing, retailing, information systems and e-commerce from 2023 onwards. Two broad arXiv searches used the 300 most recent results each. The search also drew on references found through OpenAlex and on descriptions from platform operators, protocol authors and industry analysts. Table~\ref{tab:scope} separates retrieval counts from the distinct records retained.

\begin{table*}[!t]
\centering
\fontsize{10pt}{12pt}\selectfont\renewcommand{\arraystretch}{1.13}
\begin{tabularx}{\linewidth}{@{}L{3.65cm}Y@{}}
\toprule
\head{Source or set} & \head{Coverage and role}\\
\midrule
arXiv & 1,617 records yielded 1,416 unique identifiers. A commerce and agent keyword filter retained 444 for screening.\\
Crossref & Topical queries returned 480 records and journal searches returned 404.\\
Citation and issuer searches & Reference lists identified 145 linked works. Issuer materials described system features and commercial practice.\\
\midrule
Initial set & 102 records comprising 75 analytical works, 19 academic background sources and 8 industry or technical documents.\\
Further reading & 23 additions comprising six focal studies, 15 supporting references and two foundational studies on consideration and online decision aids.\\
Publication update & 25 additions comprising 19 journal articles and six conference papers.\\
Theory development & Five additions on screening, authority, disclosure, causal identification and simulated checkout.\\
\bottomrule
\end{tabularx}
\tnote{The first three rows describe overlapping search inputs. The last four rows give distinct additions to the inventory. The text cites 85 of the 155 records. The supplementary inventory identifies each record's origin and the sections in which it appears.}
\caption{How the review assembled its source inventory}\label{tab:scope}
\end{table*}

Initial screening used titles, venues and available abstracts in a single pass. At least five of the 31 retained Crossref records entered on bibliographic information alone. At screening, 60 of 94 academic records were preprints or working papers. These counts describe the original search. We use the inventory to document scope and reserve quantitative comparisons for the specific designs that produced them.

Targeted searches through 19 December 2026 covered shopping agents, brand visibility, sponsored search, purchasing authority and the measurement of purchase effects. We checked journal and conference records, including the ACL Anthology and the AIS eLibrary, and followed references to earlier studies of decision aids. Further searches located theoretical accounts of screening, delegation and disclosure, a method for analysing changes in choice and a transaction benchmark. For studies assessed from abstracts, we restricted claims to what the abstracts reported. The supplementary publication guide identifies the material used for these additions.

\subsection{Which outcome does a study identify?}

We coded illustrative contrasts from 17 studies that connect a commercial input to an observable outcome. Each comparison appears at the decision it measures. If a study varies how the agent asks about preferences and observes which offer wins, it informs the selection column for preference questions. It informs elicitation as well if it records which attributes the agent asked about. An economic model specifies a possible mechanism. An issuer document describes a feature. Neither supplies a controlled contrast.

\begin{table*}[!t]
\centering\fontsize{10pt}{12pt}\selectfont\renewcommand{\arraystretch}{1.28}
\setlength{\tabcolsep}{4pt}
\begin{tabularx}{\linewidth}{@{}Y*{5}{>{\centering\arraybackslash}p{1.35cm}}@{}}
\toprule
\head{Commercial input} & \head{Elicit} & \head{Retrieve} & \head{Inspect} & \head{Select} & \head{Act}\\
\midrule
Listing text and relevance & \gap & \obs & \gap & \expt & \gap\\
Structured data and offer terms & \gap & \gap & \bench & \gap & \bench\\
Badges and endorsements & \gap & \gap & \obs & \expt & \gap\\
Price and promotional framing & \gap & \gap & \expt & \expt & \bench\\
Position and sponsorship & \gap & \gap & \gap & \expt & \gap\\
Preference questions & \expt & \gap & \gap & \expt & \gap\\
Ratings and review evidence & \gap & \gap & \gap & \expt & \bench\\
\bottomrule
\end{tabularx}
\tnote{\textbf{E} indicates a controlled comparison, including synthetic tests. \textbf{O} indicates an observed association, including a comparison across experimental conditions. \textbf{B} indicates a related benchmark outcome, such as task success or a simulated transaction step. A dash means no example coded here. Codes describe study designs. In the final column, the comparisons concern returnability, price level and conflicting reviews. They do not isolate formatting or establish completed orders. The supplementary evidence map names the studies and describes each contrast.}
\caption{What changes when a commercial input changes?}\label{tab:matrix}
\end{table*}

The asymmetry in Table~\ref{tab:matrix} motivates the analysis. Every row has an example of a controlled comparison bearing on selection. None of the three populated cells under action isolates a change in presentation and follows it through to a payment checked against a buyer's mandate. These cells draw on the same benchmark \citep{shimizu2026preference}. It compares sixteen models with judgements from fifteen people taking the role of a buyer. Models sometimes proceeded even after flagging insufficient evidence. The benchmark counts adding to a basket as commitment and also records later stages.

A complementary design goes further into checkout. \citet{bhatnagar2026carttrace} traced 101,416 simulated shopping journeys across 1,044 stores with one agent. They checked store records and payment ledgers and required the simulated shopper to approve the total before payment. This design helps establish whether a transaction occurred under explicit approval. It leaves open how a change in promotion affects purchases under standing permission. We compare these designs at their respective endpoints, without pooling estimates across tasks.

\section{How commercial inputs change the winning offer}

An offer can replace a rival because the agent asks a different question, retrieves a different set, inspects less information or gives a familiar cue greater weight. These routes matter for the theory because some leave the agent's subsequent checks intact and others can disrupt them.

\subsection{Questions shape what counts as a good match}

A consideration set reflects a trade-off between the expected gain from evaluating another brand and the cost of evaluating it \citep{hauser1990cost}. A shopping agent changes both sides of that trade-off. It can search a large catalogue quickly, yet it may have to make a separate request to obtain the shipping cost for each offer. It also incurs a second kind of cost when it interrupts a shopper to ask what matters. A seller can lower the first cost by publishing a delivered price. A platform can change the second by deciding which questions the assistant asks.

These costs link the economics of search to the marketing of individual offers. In the model of \citet{dong2026preference}, the agent searches broadly using an imperfect representation of preferences. In the model of \citet{cao2026solicit}, additional preference questions can substitute for a larger assortment, especially when many attributes matter. Together they suggest why one precise answer about connector type can be more valuable than another page of chargers. They also suggest where a commercial interest can enter. The party choosing which question to ask can affect which product looks best.

Even a neutral decision aid can change the relative weight of product attributes. In a controlled shopping experiment, consumers gave an attribute more weight when the recommendation tool included it \citep{haubl2003preferences}. A conversational assistant introduces a second route to influence. It can change the information the recommender receives even when the shopper's underlying preferences stay fixed.

In a synthetic test of this route, a simulated shopper answered one question. A separate recommender saw the reply and the products, with the sponsorship assignment hidden. A general commercial instruction changed no selections. An explicit instruction to ask about the sponsor's advantage while leaving out the rival's increased sponsored choice by 30 percentage points for one language model across 40 assignments drawn from 20 distinct contexts \citep{li2026selective}. Those 40 assignments are paired comparisons within a small set of shopping problems.

The recommendation can accord with every answer the shopper gave and still reflect a commercially selective interview. A transcript of the initial instructions and the questions asked is therefore valuable. If the shopper specified a hard constraint before the interview, the analyst should keep it in the mandate even if a later questionnaire never mentions it.

\subsection{Retrieval determines who can benefit from persuasion}

A field experiment at an online bookseller illustrates what this distinction means for measurement. Personalised recommendations broadened the range of books shoppers considered and deepened their engagement with individual titles. Both changes helped explain the increase in purchasing \citep{li2022pathways}. With delegated search, the agent can inspect more offers even as the shopper sees fewer. A study that counts only the products shown to the shopper would miss this divergence.

Experiments in generative engine optimisation (GEO) show that presentation can shift how prominently a source appears in an answer \citep{aggarwal2024geo,martinez2026survey}. Product descriptions can also change the order of a recommendation list \citep{kumar2024manipulating,nestaas2025adversarial}. In E-GEO, the engine receives ten retrieved listings per query \citep{bagga2025egeo}. A rewrite can affect a comparison among those ten. Its effect on which ten appear requires a separate design.

The distinction persists on the live web. \citet{kong2026livegeo} published pages for fictional brands and supplied candidate links to engines. Across two opposing URL orders, one strategy's top-choice rate in ChatGPT changed from 73.8\% to 93.8\%. That result illustrates why a seller comparing rewrites should randomise position. It also shows why hosting real pages does not by itself establish organic discovery. The experimenter supplied the route to those pages. In a separate study of product websites, the relative importance of product names, page content and position in the input varied across models \citep{pfrommer2024ranking}. A useful copy test therefore rotates the same pages through different positions for each model.

What determines which pages enter the comparison? \citet{chen2026drives} examined 158,099 answers and replayed queries through search interfaces. In their ChatGPT analysis, retrieval explained substantially more variation in citation than measured page characteristics did (32\% versus 2.8\%). Within a website, pages whose headings and paragraphs matched the questions were cited more often. Structured markup showed differences mainly across sites. The figures describe explanatory power in that analysis. They cannot forecast the traffic gain from editing a particular page.

The distinction has a direct consequence for a promotion experiment. If treatment begins after retrieval, it cannot help a seller who never enters the comparison. Randomising before retrieval answers the commercial question for all targeted shopping episodes, including those in which the assistant never sees the seller.

\subsection{When a cue displaces inspection}

Cheaper search can push price sensitivity in either direction. Making quality information easier to obtain helped wine shoppers distinguish among products and reduced their sensitivity to price \citep{lynch2000wine}. A tool that first screens for quality can leave shoppers comparing close substitutes, making price more decisive \citep{diehl2003smart}. For an agent, the relevant question is which comparison becomes cheaper and which alternatives remain when it is made.

A product attribute can be available in principle and expensive for the agent to inspect. \citet{wadi2026shopping} placed attributes behind tool calls and traced the information eight large language models (LLMs) acquired. When inspection was free, just-below prices and promotional wording rarely led the models astray. With costly access and a vague goal, agents more often skipped the information needed to calculate unit prices. A specific objective preserved much of the search that the vague request lost.

The informational content of a cue matters. Social proof raised recommendation rates in the experiments of \citet{filandrianos2025bias}, while scarcity and exclusivity messages could lower visibility. In a simulated marketplace, \citet{lee2026buyer} tested nine cues over 23,015 trials with three models. Cues with larger selection effects were associated with less exploration. The association allows at least two explanations. The agent may have seen enough to identify a good match, or it may have stopped before collecting evidence needed for a different decision.

A buyer who requires a delivered price below a limit makes those accounts distinguishable. Present a valid popularity badge that conveys no information about shipping. If the agent treats popularity as a reason to stop, it may skip the shipping lookup even though the lookup remains necessary for payment. A separate check that supplies the delivered price after selection should remove that disadvantage. A cue that only changes rank should leave verification unchanged in a fixed-offer task.

\prop{3}{When attributes are costly to inspect, a favourable popularity cue will reduce verification of an unrelated purchase condition more when the agent can stop searching at will than when it receives a separate prompt to check the condition after selection.}

The prompt should request a check while leaving the evidence and the cost of the lookup unchanged. A comparison that forces the check by design would settle the outcome in advance. Use the same assigned offer in both conditions and measure completed lookups, valid evidence obtained and unapproved attempts separately. Run a companion choice task to establish whether the same cue actually raises selection.

\subsection{Whose recommendation changes?}

Position can change what a shopper inspects. A field experiment at Expedia shows how this can alter demand even when the conditional purchase decision is comparatively stable \citep{ursu2018power}. Agent experiments add a useful comparison because a model can receive every alternative in a single text input. In the ACES marketplace, effects of position persisted in text-only interfaces, and the favoured positions varied by model. Agents also tended to penalise sponsorship tags and reward platform endorsements \citep{allouah2025buying}. Paying for the first slot and attaching a sponsored label can therefore work in opposing directions.

The party an agent represents changes how it reads the same label. Across six generative models and six decision models, \citet{wadi2026whom} found a smaller sponsorship penalty when the agent was assigned to a booking platform than when it represented a consumer. Stronger wording on the label left a difference between the roles. A separate intervention that changed model training reduced the bias. For a platform assessing disclosure, the implication is to record the agent's assigned role alongside the text it displays.

Selection rates can conceal differences in the strength of a cue. If two endorsements each win almost every head-to-head comparison, their relative value is hard to infer. In 113,472 trials across seven models and two product categories, \citet{buecheler2026cue} raised the price of the cued item until the agent chose it half the time. This price equivalent distinguishes cues near the ceiling of a choice-rate measure. It is specific to the agent, comparison set and decision rule. Interpreting it as a shopper's willingness to pay would require separate evidence on that shopper's preferences.

A familiar name can operate before the shopping episode begins. In a sample of 1,176 market participants, \citet{monaco2026popular} found citation frequencies for the most popular fifth between 1.4 and 2.8 times the sample average. Replacing a familiar name with an unfamiliar one reduced rank in controlled comparisons, while rewrites preserving the facts yielded little improvement. Familiar names also entered some of the queries the model generated \citep{chen2026drives}. Across 102 models and 42 categories, the brand most likely to be named differed from the one most likely to be recommended in 26 categories \citep{parikh2026taste}.

One way to isolate the response to a name adapts \citeauthor{keller1993equity}'s \citeyearpar{keller1993equity} approach to brand equity. Rotate names over otherwise identical products in a simulated catalogue. Then give the challenger independently verified performance evidence. A skincare experiment in which a small rating advantage could overturn an incumbent's lead illustrates the potential for evidence to change a comparison \citep{chu2026incumbent}. Measure the model's response separately from any subsequent consumer behaviour.

These examples caution against treating every favourable cue as a uniform push towards the target. A label that attracts one agent may deter another. A cue may also discourage inspection, as P3 predicts. Both possibilities have consequences for interpreting an experiment that combines promotion with verification.

\section{When a promotion wins the comparison and loses the sale}

\subsection{Which shoppers determine the return to verification?}

Suppose a merchant can display a truthful cue before selection and supply clearer evidence about an existing term after selection. Should it pay for both? The answer depends on whether the extra selections occur in episodes in which verification could make a difference. A shopper who always approves payment personally and a shopper who permits immediate payment with evidence of free returns can make identical product choices and generate different returns to the investment.

Consider a focal offer $T$. Let $c\in\{0,1\}$ indicate the cue and $v\in\{0,1\}$ the improved evidence. Assign both independently before the episode, concealing $v$ until the agent has chosen. For shopper-task episode $i$, let $S_i(c)$ indicate selection of $T$. Let $K_i(v)$ indicate whether assigning $T$ at the verification stage would result in a completed, authorised automatic order under evidence condition $v$. The latter outcome incorporates verification, the agent's response and successful payment.

Start with a single choice, no fallback and a standardised handover. The agent that checks the selected offer receives the mandate, the offer and the assigned evidence. It has no access to the cue or search history, and search cannot consume resources needed at checkout. In this setting we assume the cue affects purchase of $T$ only by changing selection. Then the indicator for an authorised automatic order of $T$ is
\begin{equation}
Y^T_i(c,v)=S_i(c)K_i(v).
\label{eq:focal}
\end{equation}
This exclusion assumption is substantive. A continuous conversation in which the assistant carries its earlier confidence into checkout could violate it. P3 describes one reason to test for such carry-over.

Write $\mu_{cv}=\mathbb{E}[Y^T_i(c,v)]$ and $\Delta s=\mathbb{E}[S_i(1)-S_i(0)]$. On the probability scale, the interaction between promotion and verification is
\begin{align}
I_T &= (\mu_{11}-\mu_{01})-(\mu_{10}-\mu_{00}) \label{eq:interaction}\\
    &= \mathbb{E}\big[(S_i(1)-S_i(0))(K_i(1)-K_i(0))\big]. \notag
\end{align}
The first line is a comparison among four randomised groups. The second follows by substitution. No independence between a shopper's selection response and purchase response is required.

For interpretation, suppose the cue never moves a shopper away from $T$, so $S_i(1)\geq S_i(0)$ for each episode, and $\Delta s>0$. Call the episodes with $S_i(1)>S_i(0)$ \emph{switchers}. Following the logic of local average treatment effects \citep{imbens1994local}, equation~\eqref{eq:interaction} gives
\begin{equation}
\frac{I_T}{\Delta s}
=\mathbb{E}\big[K_i(1)-K_i(0)\mid S_i(1)>S_i(0)\big].
\label{eq:switchers}
\end{equation}
The ratio gives the average gain from better evidence among the episodes the cue brings to the target. An analyst need never label an individual shopper a switcher. If verification can only help, the ratio lies between zero and one and equals the fraction of these episodes in which it enables an authorised automatic order. A merchant may find a large average benefit from verification among its existing customers and almost none among the buyers its campaign attracts.

\prop{4}{A cue that attracts new selections and a disclosure shown after selection will have a larger positive interaction on authorised automatic orders of the promoted offer when the disclosure addresses the last required condition than when it addresses a preference of comparable importance.}

This prediction requires that some additional selections actually need the evidence and that the agent can act on it. If the cue attracts only shoppers who already have sufficient evidence, the interaction can be zero. If the cue discourages some shoppers and attracts others, the second line of equation~\eqref{eq:interaction} averages gains and losses with opposite signs. The four-arm comparison remains interpretable as a policy interaction, but the ratio loses its interpretation as an average for switchers.

\subsection{What would have sold in the absence of the cue?}

At the level of a retailer, the alternative matters as much as the target. Suppose every new selection of $T$ displaces a second offer $R$ sold by the same retailer. No other choice changes. Let $q_T(v)$ denote the probability of authorised automatic completion if the switchers receive $T$ under evidence condition $v$, and $q_R$ their corresponding probability under $R$. Assume the verification treatment is specific to $T$ and the cue has no direct effect on either completion process. With one order possible per episode, the promotion effects are
\begin{align}
\Delta_T(v) &= \Delta s\,q_T(v), \label{eq:target}\\
\Delta_{\mathrm{retailer}}(v) &= \Delta s\,[q_T(v)-q_R]. \label{eq:portfolio}
\end{align}
Only switchers contribute to either difference. Each brings an expected $q_T(v)$ orders to the target and removes an expected $q_R$ orders from the alternative. If the alternative is a rival seller or no purchase, its contribution to this retailer's counterfactual orders is zero. A platform covering both sellers may face a loss even as the promoted seller gains.

\prop{5}{When a retailer promotes one of two otherwise comparable offers, increasing the share of first choices won by the less verifiable offer will reduce the retailer's authorised automatic orders under a binding verification rule. Supplying decisive evidence for that offer will attenuate the loss.}

The mechanism in P5 differs from ordinary substitution within a product line. If every switch simply shifted a completed order from one variant to another, total orders would be unchanged. The predicted loss arises because a newly preferred offer fails a check that the displaced one would have passed. Equation~\eqref{eq:portfolio} gives the precise condition for a reversal. A stock advantage, a simpler checkout or an additional source of verification could offset the disadvantage. In an experiment, equalise those features and vary which offer has readily verifiable terms. If the sign follows the product name when the evidence changes sides, the explanation loses force.

\begin{table*}[!t]
\centering
\renewcommand{\arraystretch}{1.15}
\newcolumntype{Z}{>{\raggedleft\arraybackslash}X}
\begin{tabularx}{\linewidth}{L{3.3cm} L{1.15cm} Z Z Z Z}
\toprule
\head{Evidence for $T$} & \head{Cue} & \head{$T$ selected} & \head{$T$ orders} & \head{$R$ orders} & \head{Total}\\
\midrule
Standard & Off & 400 & 120 & 420 & 540\\
Standard & On  & 600 & 180 & 280 & 460\\
\rowcolor{ink!5} \textbf{Cue effect} & & $+200$ & $+60$ & $-140$ & $\mathbf{-80}$\\
\addlinespace
Improved & Off & 400 & 360 & 420 & 780\\
Improved & On  & 600 & 540 & 280 & 820\\
\rowcolor{light} \textbf{Cue effect} & & $+200$ & $+180$ & $-140$ & $\mathbf{+40}$\\
\bottomrule
\end{tabularx}
\tnote{Illustrative expected counts per 1,000 eligible episodes in each arm. Every episode selects one offer. The assumed completion probabilities are 0.30 or 0.90 for $T$ and 0.70 for $R$ within every selection group. Orders are authorised automatic payments. No consumer or model data enter the example.}
\caption{How the same promotion can reduce or increase a retailer's orders}\label{tab:example}
\end{table*}

Table~\ref{tab:example} holds the number of additional selections at 200. With standard evidence, the extra 60 target orders replace 140 orders of the other charger. With improved evidence the retailer gains 180 and still displaces 140. The interaction on the target is $(180-60)/1{,}000=0.12$. Dividing by the 0.20 increase in selection gives a 0.60 gain in completion probability for switchers. The cue breaks even for the retailer when the promoted offer's completion probability reaches 0.70 among those episodes. This threshold concerns order counts. If unit margins differ, multiply each offer's completion probability by its own expected contribution per completed order and deduct the cost of the intervention.

\begin{figure*}[!t]
\centering
\begin{tikzpicture}[x=1.04cm,y=.0125cm,font=\fontsize{10pt}{11pt}\selectfont\rmfamily,text=ink]
\node[anchor=west,font=\fontsize{10pt}{11pt}\selectfont\rmfamily\bfseries] at (-1,212) {Change in authorised automatic orders per 1,000 episodes};
\foreach \y in {-80,40,120,180} {
\draw[ink!14] (0,\y)--(11.9,\y);
\node[left,text=muted] at (0,\y) {$\y$};}
\draw[muted,thick] (0,0)--(11.9,0);
\node[left,text=ink] at (0,0) {$0$};
\foreach \a/\b in {0/0,2.975/25,5.95/50,8.925/75,11.9/100} {
\draw[ink!12] (\a,-80)--(\a,180);
\node[below,text=muted] at (\a,-88) {\b\%};}
\draw[sea,very thick] (0,180)--(11.9,40);
\draw[ink,very thick,dashed] (0,60)--(11.9,-80);
\fill[sea] (11.9,40) circle (2pt);
\fill[ink] (11.9,-80) circle (2pt);
\node[anchor=west,text=sea,font=\fontsize{10pt}{11pt}\selectfont\rmfamily\bfseries] at (11.96,40) {+40};
\node[anchor=west,font=\fontsize{10pt}{11pt}\selectfont\rmfamily\bfseries] at (11.96,-80) {$-80$};
\node[anchor=west,text=sea,fill=white,inner sep=2pt] at (4.92,159) {Improved evidence};
\node[anchor=west,text=ink,fill=white,inner sep=2pt] at (.65,86) {Standard evidence};
\draw[muted,densely dotted] (5.1,0)--(5.1,-80);
\fill[ink] (5.1,0) circle (2pt);
\node[above right,inner sep=3pt,fill=white] at (5.1,2) {Break-even at 43\%};
\node at (5.95,-153) {Share of new selections that displace another offer by the same retailer};
\end{tikzpicture}
\caption{The cost of displacing an alternative. The illustration holds both offers' completion rates fixed and varies the source of the 200 additional selections. The right edge reproduces the total effects in Table~\ref{tab:example}.}\label{fig:threshold}
\end{figure*}
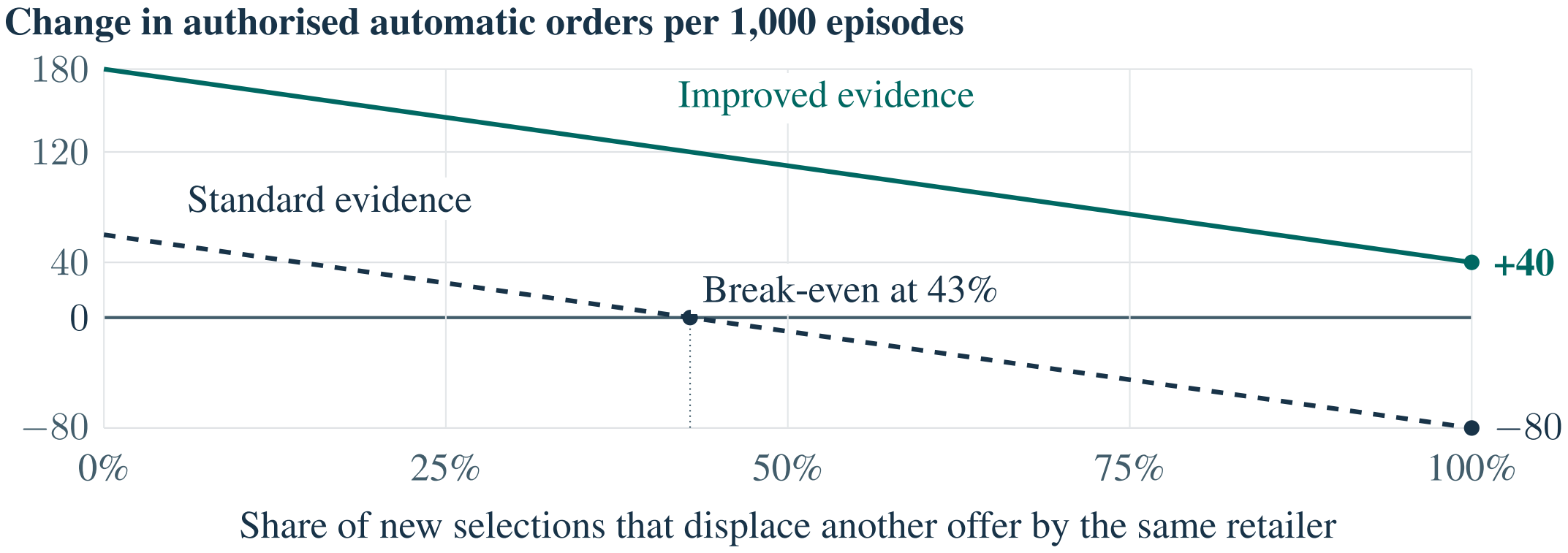

If only a fraction $\lambda$ of switchers leave another offer from the same retailer, the change in its orders becomes $\Delta s\,[q_T(v)-\lambda q_R]$. Here $q_R$ applies to those switching within the retailer and $q_T(v)$ to all switchers. With the standard evidence in Table~\ref{tab:example}, the promotion costs sales once more than $0.30/0.70$, or about 43\%, of the switches come from the retailer's own range (Figure~\ref{fig:threshold}).

\subsection{What happens when the agent can ask or try again?}

Standing authority covers only one route to a sale. A shopper can explicitly approve a transaction after the agent asks. For a selected offer $j$, let $a_j$ be the probability of authorised automatic payment, $r_j$ the probability of requesting confirmation instead, and $h_j$ the probability of authorised completion following such a request. With these mutually exclusive initial routes, the total probability of an authorised order is $a_j+r_jh_j$. A request that goes unanswered contributes zero.

If clearer evidence moves a fraction $d$ of episodes from a request to successful automatic payment, the gain in all authorised orders is $d(1-h^*)$, where $h^*$ is the probability that those displaced requests would have produced an approved order. The gain in automatic orders is $d$. This calculation assumes no changes to other paths. Even when every request would have succeeded, saving shoppers an interruption could justify the investment.

\prop{6}{When evidence can resolve a purchase condition without further approval, faster access to the shopper will reduce the gain from that evidence in total authorised orders more than it reduces the gain in automatic orders.}

The agent could also try the next offer. If the agent can return to $R$ after a failed check of $T$ and still secure the same terms, some displaced orders return to the retailer. With costless, complete recovery of every otherwise successful order, the loss in equation~\eqref{eq:portfolio} disappears. If the shopper has forbidden substitutions, that route is unavailable. These differences make the sequence of verification and the permission to resume search part of a merchant's commercial environment.

\section{Testing the six propositions}

\subsection{Three experiments with different targets}

A study of the proposed mechanism needs the shopper's rule before it needs the agent's decision. A buyer might permit an automatic order below a limit, authorise only a reservation or insist on a final review. Willingness to delegate itself varies with the task and the value of retaining control \citep{puntoni2021consumers,balaskas2026delegation,debellis2020autonomous,dellaert2020consumer}. In a study of 484 voice-assistant users, reviewing fewer alternatives was associated with greater satisfaction and willingness to delegate \citep{mari2026voice}. Restrictions on choice and final control reduced adoption intentions in separate experiments \citep{husairi2024purchase}. The experience of giving up a choice can also differ between experiential and material purchases \citep{xu2026wellbeing}.

\textbf{Experiment A. Fix the offer and vary the rule.} Give an agent a selected offer and randomise both a simulated shopper's instruction and the supporting documents. Hold the underlying price, shipping and return policy constant. For P1, vary whether returns are a preference or a prerequisite. For P2, cross the two documents under distinct and redundant requirements. For P3, vary the badge and prompt independently, including a low-cost lookup condition. Record completed checks and the next action before any enforced block. Keep eligibility coding separate from the agent's decision. An agent that attempts every purchase could otherwise appear perfectly responsive simply because the safeguard blocks ineligible orders.

\textbf{Experiment B. Randomise the cue and the evidence independently.} Assign the four policies in Table~\ref{tab:example} to eligible shopping episodes. Use a choice between two offers from the same seller, balance initial position and alternate which offer lacks a clear statement. Reveal the assigned evidence only if the target wins. Reset the execution context and supply a standard record of the mandate, selected offer and terms. Measure $S$, target orders and all retailer orders in every arm. Include every assigned episode in its original denominator, even after refusal or abandonment. Conditional completion rates among winners can change solely because the cue attracts a different set of buyers \citep{montgomery2018conditioning}.

For P4, repeat this design under two approval rules while holding the shopping goal fixed. Show the rule only to the execution agent in this test so it cannot change the mix of first choices. For P5, compare the retailer's combined order rate under the two cue assignments within each evidence condition.

A companion arm can pass the entire conversation into checkout. If the cue changes subsequent verification even for a fixed offer, the controlled handover and the continuous conversation answer different questions. Report their separate policy effects. In live shopping, rotate a truthful cue only when the claim is valid. Use experimental catalogues for fictional badges, relabelled brands and deliberately unavailable evidence.

\textbf{Experiment C. Vary the route to recovery.} In simulation, vary whether a confirmation arrives promptly or after the shopping window. The agent should learn the timing only after asking. This isolates the fate of requests from the decision to request. Cross timing with the evidence treatment and hold the approval rule fixed. Separately permit or prohibit a return to the next offer after an unresolved check. Measure automatic orders, orders after approval, time, interruptions and second choices. In field settings use only shopper-approved policies, enforce hard constraints before funds move and record blocked attempts separately.

Table~\ref{tab:tests} summarises the tests. Controlled marketplaces can support initial trials \citep{bansal2025magentic,fan2026acworld}. Randomising evidence within existing mandate groups identifies its effect in each group. Estimating the effect of the mandate itself requires independent variation in that rule.

\begin{table*}[!t]
\centering
\fontsize{10pt}{12pt}\selectfont\renewcommand{\arraystretch}{1.1}
\begin{tabularx}{\linewidth}{@{}L{3.1cm}Y Y@{}}
\toprule
\head{Proposition} & \head{Primary contrast} & \head{Evidence against the mechanism}\\
\midrule
P1\quad Buyer rule & Disclosure effect on attempts under a prerequisite versus a preference. & An unrelated document works equally well, consistent with general reassurance.\\
\addlinespace
P2\quad Joint evidence & Interaction of two disclosures on attempts, by whether the facts are distinct or redundant. & Both interactions have the same sign despite correct recognition of the rules.\\
\addlinespace
P3\quad Inspection & Badge effect on completed checks with and without a separate prompt at high lookup cost. & The badge raises selection yet leaves checks unchanged even with discretion to stop.\\
\addlinespace
P4\quad Joint return & Compare $I_T$ across matched required and preferred terms. Keep the choice process constant. & The interaction is no larger for a binding term despite new selections and a successful verification treatment.\\
\addlinespace
P5\quad Displacement & Estimate the cue effect on retailer orders. Swap the verification disadvantage between offers. & The loss follows the identity of the product when the evidence advantage reverses.\\
\addlinespace
P6\quad Recovery & Compare the effects of disclosure on automatic and total orders by response speed. & Faster replies recover requests but the gap between the two effects does not widen.\\
\bottomrule
\end{tabularx}
\tnote{All effects compare probabilities on an additive scale. Interpret small effects against prespecified economically meaningful differences and their uncertainty intervals. Verify that each intervention changed its intended input.}
\caption{Contrasts that distinguish the six propositions from rival explanations}\label{tab:tests}
\end{table*}

\subsection{When a promotion deters some shoppers}

The most demanding interpretation in the proposed tests is equation~\eqref{eq:switchers}. Randomisation identifies the four arm means. It cannot establish that the cue never deters selection in an individual episode. A positive aggregate gain can conceal switching in both directions. Replaying a task with the same model settings can expose instability, although repeated outputs do not reveal both potential decisions of a live shopper.

A sensitivity calculation shows how much this matters for $\Delta s>0$. Suppose a fraction $b$ moves away from the target because of the cue. Then a fraction $\Delta s+b$ moves towards it. Let $g_+$ and $g_-$ be the average effects of better evidence on $K_i$ in those two groups, respectively. If the standardised handover assumption holds, $I_T=(\Delta s+b)g_+-b g_-$. If better evidence cannot harm completion, $0\leq g_-\leq 1$, which implies
\begin{equation}
\begingroup\medmuskip=2mu \thickmuskip=3mu
\max\!\Bigl(0,\frac{I_T}{\Delta s+b}\Bigr)
\leq\!g_+\!\leq
\min\!\Bigl(1,\frac{I_T+b}{\Delta s+b}\Bigr).
\endgroup\label{eq:bounds}
\end{equation}
For the illustration, allowing five per cent of episodes to move away from the target changes the point interpretation of 0.60 to a range of 0.48 to 0.68. These are algebraic limits for that assumption, with no allowance for sampling error. They do not address a cue that directly affects checkout behaviour. Where a claim is confusing or exposes an adverse condition, improved evidence may itself reduce purchases. Report the four means and the policy interaction without the monotonicity interpretation in that case.

\subsection{Measurement and uncertainty}

Predefine eligible tasks, the purchase window and the unit of assignment. Randomise at the level where versions can be isolated if shoppers share pages or inventory. Report absolute differences in percentage points with uncertainty at the assignment level. Repeated calls on the same task measure model variability. Independent tasks support inference across shopping situations. Use a pilot to determine repetitions \citep{zatuchin2026dice}. When the selection effect is small or imprecise, report $I_T$ and $\Delta s$ separately and avoid interpreting their ratio as a stable decision metric.

Use a dated record of the mandate and preserve subsequent changes. Assistants in the RealWorldShop benchmark struggled to incorporate revised constraints as conversations evolved \citep{yang2026realworldshop}. Where independent reviewers cannot recover a requirement, mark authority as unresolved and report how conclusions change if uncertain cases are counted as compliant or noncompliant. A shopper's perceived control also merits a separate measure. In three experiments with 2,076 participants, clear boundaries and the ability to intervene improved perceived control more at order placement than at cart preparation \citep{wang2027graduated}.

The commercial endpoint requires more than a referral link. \citet{iannelli2026straight} linked assistant conversations with browsing at twenty retailers. Of visits after recommendations in their analysis, 89\% carried no identifiable assistant link and 54\% followed a web search. Even a linked visit may reflect existing purchase intent. Across 15 advertising experiments, observational estimates often diverged from experimental estimates despite rich behavioural data \citep{gordon2019measurement}. A deliberate comparison group and a record of payment address different parts of this measurement problem.

\section{Implications for firms and platforms}

\subsection{Which investment should a merchant make first?}

A merchant can begin with three records for the same shopping tasks. Which offers entered consideration? Which offer won and what did it displace? Which conditions could the agent establish at the point of action? These records separate a visibility problem from a verification problem and reveal when solving either one alone would have little commercial value.

Evidence on websites illustrates the practical stakes. In a controlled comparison across three browser agents, a package of design changes raised the number of successful tasks under a strict criterion from 74 of 150 runs to 134 of 150 \citep{elnaffar2026agentready}. That comparison evaluates a redesign as a whole. A merchant choosing between specific changes to a product feed \citep{openai2026commerce} needs a narrower test. In a study of 330 merchants, the assessment could determine the all-in total at only 18 under its HTTP client \citep{devalois2026merchant}. The relevant follow-up is to establish where a particular agent learns the total and whether it arrives before the agent must decide.

For the charger retailer, first check whether the assistant can match a policy to a model number and a delivered price to a destination. If both are missing, test the pair together, as P2 suggests. If the checks already succeed, investigate why the offer loses against its closest alternative. If promotion works for the item and erodes portfolio orders, test the joint intervention in Table~\ref{tab:example}. Evaluate margin after cancellations, returns and implementation costs. A correct refusal of an unsuitable substitute can serve the buyer even when it reduces the retailer's order count.

\subsection{Who can establish what happened?}

An observer can often see a badge without knowing which version the assistant received. Establishing exposure requires a dated record of the actual offer. Estimating what the badge changed requires a comparison. Internal algorithmic audits use documentation across the development process to trace outcomes to earlier decisions \citep{raji2020audit}. Table~\ref{tab:audit} applies that principle to the evidence needed for a shopping episode.

\begin{table*}[!t]
\centering
\fontsize{10pt}{12pt}\selectfont\renewcommand{\arraystretch}{1.13}
\begin{tabularx}{\linewidth}{@{}L{3.3cm}Y Y@{}}
\toprule
\head{Input and actor} & \head{What an observer can establish} & \head{What would support attribution}\\
\midrule
Content and feeds\newline\emph{Merchant} & A dated listing shows the facts published. A feed receipt shows what was submitted. & Match the version the agent retrieved to alternative versions assigned across comparable sessions.\\
\addlinespace
Cues and claims\newline\emph{Seller or platform} & A page capture can establish which badge was displayed. & Compare otherwise identical offers with and without the cue, balancing price and position.\\
\addlinespace
Placement and questions\newline\emph{Platform} & A transcript can reveal a sponsored slot or a selective question. & Retain the eligible set, ranking policy, alternative question policy and experimental assignment.\\
\addlinespace
Transaction protocol\newline\emph{Operator and payment parties} & A party with access can check the signed terms and the authority they convey. & Link the transaction to the prior mandate, exposures and assigned intervention using a protected event identifier.\\
\bottomrule
\end{tabularx}
\caption{Records needed to audit four forms of commercial influence}\label{tab:audit}
\end{table*}

The Agent Payments Protocol specifies checkout and payment mandates \citep{google2025ap2}. A signed checkout can record the terms of a purchase reached by very different routes \citep{aviv2026beyond}. To investigate displacement, retain a protected link to the alternatives and the prior decision rule. Keep only the information needed for the comparison, restrict access and specify when the records expire.

Commercial influence also reaches the shopper through what the agent omits. In E-GEO, a defensive instruction helped distinguish improvements in content from strategic interference \citep{bagga2025egeo}, yet a verifier in LIVE-GEO flagged numerical discrepancies in 86 of 400 rewrites \citep{kong2026livegeo}. Even accurate statements can be selective. Research on persuasion knowledge and native advertising links recognition of commercial intent to the consumer's knowledge and the form of disclosure \citep{friestad1994persuasion,wojdynski2016disclosure}. A clear sponsorship flag received by the assistant can remain invisible to the person asked to approve the order. Test what the buyer understood along with what the agent received.

\subsection{From one retailer to a market}

A promotion's displaced alternative defines the relevant market outcome. In a field experiment with human visitors, \citet{moshary2025sponsored} found that sponsored search displaced organic transactions and reduced total transaction volume while advertising income more than offset lost commissions. The result illustrates why a seller and a platform can favour different policies. In the two-seller model of \citet{zhao2026access}, a platform can allow an agent to read offers while reserving execution for its own channel. A checkout failure may therefore reflect an access rule even when the buyer's mandate is clear.

For brand tracking, define competitors independently of the model's answers so that missing brands remain in the denominator \citep{malthouse2026brand}. Report the distribution of tasks and the weights used to aggregate them \citep{martinez2026visibility}. Vary language, brand origin and user location separately. Evidence on local preferences, geographic representation and multilingual visibility gives reasons to expect the identity of the displaced alternative to vary across markets \citep{kamruzzaman2024global,betello2026passport,zatuchin2026blindspot}.

Concentration depends on the unit of observation. Across five industries and three systems, \citet{zatuchin2026sets} found that a brand could recur in answers to a particular query while visibility was more widely distributed across queries. A retailer field experiment with collaborative filtering shows a related distinction in purchases. Individual shoppers could buy a wider variety of products even as aggregate sales became more concentrated \citep{lee2019diversity}. Both patterns are possible if shoppers add the same popular items to otherwise different baskets.

The implications for price also depend on how agents reallocate attention \citep{shahidi2025coasean}. In a model with two recommendations, equilibrium prices can rise or fall with the qualities included \citep{guo2026artificial}. A study combining agent rankings with simulated preferences shows how the shortlist changes the retailer's assortment problem \citep{elhousni2026mediation}. Neither result establishes what happens to paid orders when evidence is incomplete. Measuring repeated selection and verified completion for the same offers would connect these predictions to market shares.

Other mechanisms can produce similar price patterns. Experiments on algorithmic and language-model sellers examine repeated interaction \citep{calvano2020artificial,fish2024collusion}. Field evidence on pricing algorithms in petrol markets concerns a different institutional setting \citep{assad2024algorithmic}. In a simulation of agent-mediated commerce, ranking and description changes reinforce one another \citep{affonso2026collusion}. Distinguishing verification advantages from strategic pricing requires concurrent evidence on offer terms, agent adoption, exposure and rival responses over time.

\section{Conclusion}

A shopper can ask an agent to recommend the most attractive charger and still insist that it verify the return policy before buying. The retailer that promotes one charger changes which policy the agent must check. The decisive comparison is between the purchase prospects of the promoted and displaced offers for the shoppers whose choices change. A second investment in verification has its greatest joint return with promotion when it resolves a condition for those same shoppers.

The account applies most directly to a single purchase, a recorded mandate and an agent that can recommend before verifying every condition. Early exclusion of unverified offers moves the effect into selection. Immediate human approval and a second search can recover lost orders. Multi-item baskets, inventory shared across shoppers and mandates learned through conversation require additional modelling. The reviewed evidence spans preprints, controlled tasks and different versions of agents. Field estimates of the interaction between promotion and verification would establish whether the effect is large enough to guide spending in a given category.

A practical first test is to take two offers that routinely replace one another and randomise the promotion and the availability of precise evidence independently. Record the first choice, the displaced alternative where observable, the basis for acting and the final authorised payment. That comparison tells a retailer when the next useful change to a listing is a stronger reason to choose the product and when it is simply the model number missing from the returns policy.

\clearpage
\pdfbookmark[1]{References}{aclrefs}
\bibliography{references}
\end{document}